\documentclass[letterpaper]{article} 
\usepackage{aaai2027}  
\usepackage[hyphens]{url}  
\usepackage{graphicx} 
\usepackage{natbib}  
\usepackage{caption} 
\usepackage{amsmath,amssymb,amsthm}
\usepackage{pifont}
\usepackage{booktabs}
\usepackage{colortbl}
\usepackage{multirow}

\newtheorem{observation}{Observation}

\title{AdaELF: Adaptive Sampling for Efficient Embedded Language Flows\\via Convergence-Aware Early Stopping and $\hat{x}_0$-Decoding}

\author{
    Fei Zuo\textsuperscript{\rm 1}\equalcontrib,
    Yizhou Huang\textsuperscript{\rm 2}\equalcontrib\corresponding,
    Kezhi Wang\textsuperscript{\rm 2}\corresponding
}
\affiliations{
    \textsuperscript{\rm 1}Fudan University\\
    \textsuperscript{\rm 2}Brunel University of London\\
    26163050037@m.fudan.edu.cn, \{byyh009, Kezhi.Wang\}@brunel.ac.uk
}

\begin{document}

\maketitle

\begin{abstract}
Embedded Language Flows (ELF) achieve state-of-the-art quality among diffusion-based text generators, yet require 32--64 iterative denoising steps per sample, a 32--64$\times$ overhead over single-pass models that severely limits deployment in latency-sensitive applications. Existing diffusion acceleration methods cannot be applied to ELF: discrete-diffusion early stopping relies on per-token confidence that is absent in continuous embedding space, while image-diffusion schedulers operate on pixel-space metrics that do not correspond to text quality. In this work, we observe that under ELF's x-prediction parameterization, the clean embedding estimate $\hat{x}_0^{(t)}$ converges well before the sampling trajectory completes, and that decoding from this early estimate yields equal or superior quality to the trajectory endpoint. Exploiting this property, we propose \textbf{AdaELF}, a training-free adaptive sampling method that monitors \emph{embedding drift} (the L2 change between consecutive $\hat{x}_0$ predictions) to determine per-sample stopping points with negligible overhead. AdaELF reduces neural function evaluations (NFE) by 79\% on WMT14 De-En (64$\to$13.2 steps) at 30.8 BLEU with 3.9$\times$ wall-clock speedup, 85\% on XSum with 4.2$\times$ speedup, and 66\% on OpenWebText with 3.0$\times$ speedup while improving perplexity from 23.4 to 21.0 (distinct-2 from 0.485 to 0.327). Preliminary experiments on Diffusion-LM show that the early $\hat{x}_0$ convergence phenomenon extends beyond ELF, suggesting broader applicability to continuous embedding-space language models.
\end{abstract}

\section{Introduction}

\begin{figure}[t]
\centering
\includegraphics{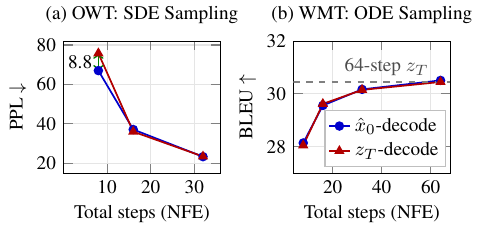}
\caption{$\hat{x}_0$-decode vs.\ $z_T$-decode at different NFE budgets. \textbf{(a)} Under SDE sampling (OWT, PPL$\downarrow$), $\hat{x}_0$-decode is substantially better at low steps (8-step: 67.0 vs.\ 75.8 PPL). \textbf{(b)} Under ODE sampling (WMT, BLEU$\uparrow$), both decode sources are equivalent. In both cases, quality saturates early, motivating adaptive stopping.}
\label{fig:motivation}
\end{figure}

Diffusion-based language models have emerged as compelling alternatives to autoregressive generation, offering parallel token generation and natural bidirectional context \cite{austin2021structured,li2022diffusionlm,he2023diffusionbert,ho2020denoising}. Among these, Embedded Language Flows (ELF) \cite{elf2024} represent the current state-of-the-art by combining flow matching \cite{lipman2023flow,liu2023flow} with continuous T5 embeddings \cite{raffel2020exploring}, achieving quality competitive with GPT-2 scale autoregressive models \cite{radford2019language} on translation, summarization, and unconditional generation. Despite their generation quality, deploying ELF in practice is hindered by a fundamental efficiency problem: the model requires 32--64 neural function evaluations (NFE) per sample, each involving a full Transformer \cite{vaswani2017attention} forward pass without KV-cache amortization. This incurs 32--64$\times$ the cost of single-pass models, severely limiting deployment in latency-sensitive applications such as interactive assistants and real-time translation.

A natural approach to reducing this cost would be to reuse the adaptive inference techniques developed for other diffusion models. However, prior diffusion acceleration methods fall into two families, neither of which transfers to ELF's continuous embedding space. (1) Discrete-diffusion methods exploit per-token confidence from the masking mechanism to enable token-level early stopping \cite{sahoo2024simple,kim2025tta,fastdllm2025}, but ELF operates in a continuous latent space with no discrete token-level confidence signal. (2) Image-diffusion methods use dedicated ODE solvers \cite{lu2022dpmsolver}, which are training-free and complementary to our method but apply one step budget to all samples, or learned schedulers \cite{huang2024adadiff} and consistency distillation \cite{song2023consistency,luo2023latent}, which require additional training and rely on pixel-space metrics unrelated to text quality. As a result, no existing method adapts ELF's step count to each sample without retraining.

In this work, we find that such a method can in fact be derived from a previously unexplored property of ELF's x-prediction parameterization: the clean embedding estimate $\hat{x}_0^{(t)} = f_\theta(z_t, t)$ stabilizes well before the sampling trajectory completes (Figure~\ref{fig:motivation}). The standard pipeline discards this early-stabilized estimate and continues additional denoising steps toward $z_T$. However, since the decode pathway is trained exclusively on clean embeddings, decoding directly from the converged $\hat{x}_0^{(t)}$ yields equal or superior quality while eliminating the majority of computation.

Exploiting this property, we propose \textbf{AdaELF}, a training-free adaptive sampling method for ELF. AdaELF monitors \emph{embedding drift}, defined as the L2 change between consecutive $\hat{x}_0$ predictions, as a lightweight convergence signal that reliably detects $\hat{x}_0$ stabilization with negligible overhead ($\mathcal{O}(BLD)$ vector norm per step). Once drift falls below a calibrated threshold and a minimum step floor is met, AdaELF terminates the trajectory and decodes from $\hat{x}_0^{(t^*)}$ rather than continuing to $z_T$. The threshold is calibrated once via offline simulation on a small validation set and transfers well across tasks sharing the same sampler.

In summary, the contributions of our work are as follows:
\begin{itemize}
    \item We identify and analyze the \emph{early convergence of $\hat{x}_0$} phenomenon in ELF's x-prediction parameterization, and show that decoding from the early-stabilized $\hat{x}_0$ yields equal or superior quality to the trajectory endpoint $z_T$, eliminating decoder distribution mismatch.
    
    \item We propose AdaELF, a training-free adaptive sampling method that uses embedding drift as a lightweight convergence signal for per-sample early stopping, achieving 66--85\% NFE reduction across three diverse tasks (WMT14, XSum, OpenWebText) with 3.0--4.2$\times$ measured wall-clock speedup while maintaining or improving quality.
    
    \item We demonstrate that the early $\hat{x}_0$ convergence principle generalizes beyond ELF: applying drift-based stopping to Diffusion-LM yields 89\% NFE reduction, suggesting the phenomenon is a shared property of continuous embedding-space language models.
\end{itemize}

\section{Related Work}

\subsection{Diffusion Language Models}
Text generation via diffusion has been explored in both discrete \cite{austin2021structured,he2023diffusionbert,sahoo2024simple,lou2024discrete,nie2025large} and continuous \cite{li2022diffusionlm,dieleman2022continuous,chen2023analog} formulations. Discrete approaches mask and predict tokens directly, enabling confidence-based early stopping at the token level. Continuous approaches operate in embedding space, offering smoother optimization but losing direct token-level control. ELF \cite{elf2024} achieves state-of-the-art among continuous methods by combining T5 embeddings with flow matching and x-prediction, reaching perplexity competitive with GPT-2. Unlike these prior works, our method targets the convergence properties specific to x-prediction, where the clean estimate stabilizes well before the trajectory completes. Semi-autoregressive diffusion \cite{han2023ssdlm} and sequence-to-sequence diffusion \cite{gong2023diffuseq} also operate in continuous spaces but do not address adaptive stopping.

\subsection{Adaptive Inference for Diffusion Models}
In image diffusion, DDIM \cite{song2021ddim} accelerates DDPM \cite{ho2020denoising} sampling via deterministic reverse processes, DPM-Solver \cite{lu2022dpmsolver} achieves high-quality generation in around 10 steps via dedicated ODE solvers, and AdaDiff \cite{huang2024adadiff} uses reinforcement learning for dynamic step scheduling. For discrete text diffusion, per-token confidence from the masking mechanism enables early stopping \cite{sahoo2024simple}, token timestep allocation \cite{kim2025tta} adaptively assigns denoising budgets across positions, and few-step flow matching \cite{monsefi2025fsdfm} trains step-aware models to make large jumps. Adaptive methods rely on domain-specific convergence criteria (pixel-space metrics or token-level confidence) that do not transfer to continuous embedding flows, where quality depends on the convergence of embedding-space predictions projected through a learned unembedding.

\subsection{Consistency and Progressive Distillation}
Consistency Models \cite{song2023consistency} enforce self-consistency along the ODE trajectory to enable single-step generation; LCM \cite{luo2023latent} extends this to latent diffusion \cite{rombach2022high} with classifier-free guidance. Progressive distillation \cite{salimans2022progressive} and guidance distillation \cite{meng2023distillation} train student models to match teacher behavior in fewer steps. The stochastic interpolant framework \cite{albergo2023stochastic} and score-based SDEs \cite{song2021scorebased} provide theoretical foundations for continuous diffusion but do not address inference-time acceleration without retraining. All distillation approaches require substantial training computation (thousands of GPU hours). In contrast, AdaELF exploits the inherent convergence of ELF's x-prediction to achieve comparable or greater step reduction without any retraining.

\begin{figure*}[t]
\centering
\includegraphics{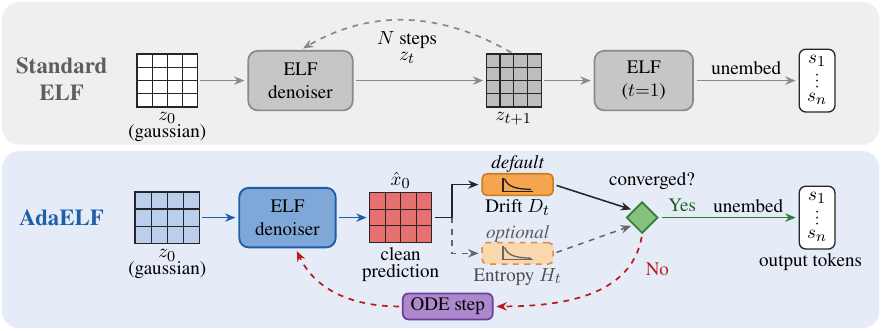}
\caption{Overview of AdaELF. At each denoising step, the model produces a clean prediction $\hat{x}_0^{(t)}$, on which we compute embedding drift. Once drift falls below a calibrated threshold and a minimum step floor is met, we stop and decode directly from $\hat{x}_0^{(t^*)}$ rather than continuing the trajectory to $z_T$. The dashed entropy branch is optional; the default uses drift alone.}
\label{fig:overview}
\end{figure*}

\section{Motivation}
\label{sec:motivation}

\subsection{The $\hat{x}_0$-Decode Insight}

We observe a key phenomenon, illustrated in Figure~\ref{fig:motivation}: at the same step budget, decoding from the clean prediction $\hat{x}_0^{(t)} = f_\theta(z_t, t)$ is comparable in quality to decoding from the trajectory point $z_T$, and substantially better at low step counts under SDE sampling. Under ODE sampling, both decode sources yield equivalent quality, confirming $\hat{x}_0$ as a valid decode target. Quality saturates early: 97\% of the 64-step BLEU is achieved by step 16, motivating convergence-aware early stopping. We formalize this observation:

\begin{observation}[Early Convergence of $\hat{x}_0$]
\label{obs:convergence}
We empirically observe that under ELF's x-prediction parameterization (Eq.~\ref{eq:flow}), the clean embedding estimate $\hat{x}_0^{(t)} = f_\theta(z_t, t)$ stabilizes well before $z_T$ reaches $t\!=\!1$ (Figure~\ref{fig:motivation}). This motivates convergence-aware early stopping: once $\hat{x}_0^{(t)}$ has converged, the remaining denoising steps contribute diminishing returns while the trajectory endpoint $z_T$ may accumulate discretization artifacts.
\end{observation}

Since the decode pathway is trained exclusively on clean embeddings $x_0$ (Eq.~\ref{eq:ce}), it performs optimally on inputs from the clean embedding manifold. The x-prediction parameterization ensures that $\hat{x}_0^{(t)}$ directly estimates $x_0$ at every step, so it lies near this manifold throughout sampling. In contrast, $z_T$ retains discretization artifacts, placing it slightly off the optimal input domain. Decoding from the early-converged $\hat{x}_0$ thus provides equal or superior quality to waiting for trajectory completion.

This insight reframes the stopping problem entirely: we need not wait for the trajectory to complete; we only need $\hat{x}_0$ to converge. Table~\ref{tab:motivation} quantifies this across tasks and sampling strategies.

\begin{table}[t]
\centering
\small
\begin{tabular}{c l ccc}
\toprule
& \textbf{Decode from} & \textbf{8} & \textbf{16} & \textbf{32} \\
\midrule
\multirow{2}{*}{OWT} & $z_T$ (PPL$\downarrow$) & 75.8 & 36.0 & 23.4 \\
& $\hat{x}_0$ (PPL$\downarrow$) & \textbf{67.0} & 37.1 & \textbf{23.3} \\
\midrule
& \textbf{Decode from} & \textbf{8} & \textbf{16} & \textbf{32/64} \\
\midrule
\multirow{2}{*}{WMT} & $z_T$ (BLEU$\uparrow$) & 28.0 & 29.6 & 30.2 / 30.5 \\
& $\hat{x}_0$ (BLEU$\uparrow$) & 28.1 & 29.6 & 30.2 / 30.5 \\
\bottomrule
\end{tabular}
\caption{Quality at different NFE budgets comparing $z_T$-decode vs.\ $\hat{x}_0$-decode. On OWT (SDE, PPL$\downarrow$), $\hat{x}_0$-decode is substantially better at low step counts (67.0 vs.\ 75.8 at 8 steps) due to SDE noise insulation. On WMT (ODE, BLEU$\uparrow$), both decode sources yield equivalent quality, validating $\hat{x}_0$ as a decode target for adaptive stopping.}
\label{tab:motivation}
\end{table}

Under SDE sampling (OWT), $\hat{x}_0$-decode provides a clear advantage at low step counts: at 8 steps, PPL improves from 75.8 to 67.0 (11.6\% reduction) because $\hat{x}_0$ is insulated from the noise injections that corrupt $z_T$ in the stochastic trajectory. Under ODE sampling (WMT), both decode sources yield virtually identical quality at all step counts, confirming that $\hat{x}_0$ is a valid and equivalent decode target. Critically, this validates the foundation of our approach: once $\hat{x}_0$ converges (monitored via embedding drift), decoding from it incurs no quality loss compared to continuing the trajectory, enabling quality-preserving early stopping. Combined with the fact that $\hat{x}_0$ stabilizes within 12--16 steps while the trajectory requires 32--64 steps, this justifies AdaELF's 79--85\% NFE reduction.

\section{Preliminaries}
\label{sec:preliminaries}

\subsection{ELF Inference}

ELF \cite{elf2024} generates text by learning a continuous flow in T5 embedding space \cite{raffel2020exploring}. Given target tokens $y = (y_1, \ldots, y_L)$, the model operates on clean embeddings $x_0 = \text{T5-Enc}(y) \in \mathbb{R}^{L \times D}$ and learns a conditional flow matching objective \cite{lipman2023flow,liu2023flow}. The forward noising process constructs interpolants:
\begin{equation}
z_t = t \cdot x_0 + (1-t) \cdot \epsilon, \quad \epsilon \sim \mathcal{N}(0, \sigma^2 I),
\label{eq:interpolant}
\end{equation}
where $t \in [0,1]$ and $\sigma$ controls noise scale. A denoiser $f_\theta$ is trained to predict the clean embedding from noisy input:
\begin{equation}
\mathcal{L}_\text{flow} = \mathbb{E}_{t, x_0, \epsilon}\left[\| f_\theta(z_t, t) - x_0 \|^2\right].
\label{eq:flow}
\end{equation}

ELF uses a shared-weight architecture: a single network $\text{net}_\theta(z, t, \text{mode})$ based on a 12-layer Transformer \cite{vaswani2017attention} with rotary position embeddings \cite{su2024roformer} serves both denoising and decoding, controlled by a binary mode token. In \textsc{denoise} mode, the network outputs the clean embedding estimate via Eq.~\ref{eq:flow}. In \textsc{decode} mode ($t\!=\!1$), it applies a learned unembedding projection $W$ to produce token logits, trained via cross-entropy:
\begin{equation}
\mathcal{L}_\text{CE} = -\mathbb{E}_{x_0}\!\left[\frac{1}{L}\sum\nolimits_l \log p_\theta(y_l \mid x_0)\right],
\label{eq:ce}
\end{equation}
where $p_\theta(y_l \mid x_0) = \text{softmax}(W \!\cdot\! \text{net}_\theta(x_0, 1, \text{decode}))_l$. Training alternates between modes (80\% denoise, 20\% decode). The decode pathway is trained exclusively on clean $x_0$, never on noisy or partially-denoised inputs.

At inference, the standard pipeline samples $z_0 \sim \mathcal{N}(0, \sigma^2 I)$ and integrates the probability flow ODE from $t=0$ to $t=1$ using $N$ discrete Euler steps:
\begin{equation}
z_{t+\Delta t} = z_t + \Delta t \cdot v_\theta(z_t, t), \quad v_\theta = \frac{f_\theta(z_t, t) - z_t}{1 - t},
\label{eq:euler}
\end{equation}
where $v_\theta$ is the velocity field derived from the clean prediction $\hat{x}_0^{(t)} = f_\theta(z_t, t)$. The final tokens are decoded from the trajectory endpoint: $\hat{y} = \arg\max\, W \cdot \text{net}_\theta(z_T, 1, \text{decode})$. For SDE sampling, each step except the last first re-noises the state to $(1-\gamma\Delta t)\, z_t + \gamma\Delta t\, \epsilon'$ with fresh $\epsilon' \sim \mathcal{N}(0, \sigma^2 I)$ and moves the time back to $(1-\gamma\Delta t)\, t$.

\section{Methodology}
\label{sec:method}

AdaELF operates as a lightweight wrapper around the standard ELF sampling loop (Figure~\ref{fig:overview}). At each denoising step, we extract the clean prediction $\hat{x}_0^{(t)}$ and compute embedding drift, which measures how much $\hat{x}_0$ changes between consecutive steps in L2 norm. Once drift falls below a calibrated threshold and a minimum step floor is met, we terminate the trajectory and decode from $\hat{x}_0^{(t^*)}$ rather than continuing to $z_T$. The remainder of this section details the signal design, threshold calibration, and batch-level inference strategy.

\subsection{Convergence Signals}

We design four candidate signals that monitor $\hat{x}_0$ convergence during the sampling trajectory. The signals operate on the clean prediction $\hat{x}_0^{(t)} = f_\theta(z_t, t) \in \mathbb{R}^{L \times D}$ available at each step. Among these, embedding drift requires only a vector norm and is essentially free; we adopt it as the sole stopping signal in AdaELF (see the analysis below).

\subsubsection{Embedding Drift.} The primary signal measures how the clean prediction changes between consecutive steps in L2 norm:
\begin{equation}
D_t = \frac{1}{L} \sum_{l=1}^L \| \hat{x}_{0,l}^{(t)} - \hat{x}_{0,l}^{(t-1)} \|_2,
\label{eq:drift}
\end{equation}
where $L$ is the sequence length. When $D_t \to 0$, the model's clean estimate has stabilized. This signal directly measures what we care about: stability of the decoder input. Because the formula does not normalize by the time step size $\Delta t$ or the embedding dimension $D$, thresholds are specific to a given time schedule (e.g., logit-normal); however, the transfer experiment in the Ablation Study shows that thresholds generalize well across tasks sharing the same schedule.

\subsubsection{Decoder Entropy.} We pass $\hat{x}_0^{(t)}$ through the unembedding projection $W$ and measure token-level uncertainty:
\begin{equation}
H_t = -\frac{1}{L} \sum_{l=1}^L \sum_{v=1}^{|V|} p_{l,v}^{(t)} \log p_{l,v}^{(t)},
\label{eq:entropy}
\end{equation}
where $p^{(t)} = \text{softmax}(W\!\cdot\!\text{net}_\theta(\hat{x}_0^{(t)}, 1, \text{decode}))$ and $|V|$ is vocabulary size. Low entropy indicates confident token predictions.

\subsubsection{Velocity Norm.} We measure the magnitude of the predicted flow field:
\begin{equation}
V_t = \frac{1}{L} \sum_{l=1}^L \left\| \frac{\hat{x}_{0,l}^{(t)} - z_{t,l}}{1 - t} \right\|_2.
\label{eq:velocity}
\end{equation}

\subsubsection{Decode Stability.} We measure the fraction of token positions with unchanged argmax predictions between consecutive steps:
\begin{equation}
S_t = \frac{1}{L} \sum_{l=1}^L \mathbf{1}\left[\arg\max_v p_{l,v}^{(t)} = \arg\max_v p_{l,v}^{(t-1)}\right].
\label{eq:stability}
\end{equation}

\begin{figure}[t]
\centering
\includegraphics{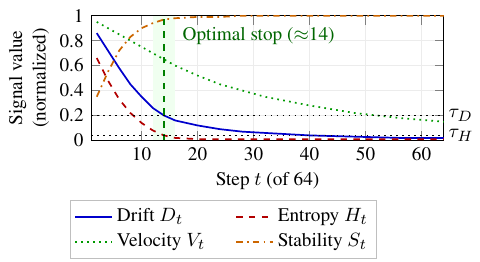}
\caption{Convergence signal profiles on WMT14 (64-step ODE, averaged over 128 validation samples). Drift and entropy converge rapidly by step 14, while velocity remains elevated throughout, explaining its unsuitability as a stopping criterion.}
\label{fig:signals}
\end{figure}

\subsection{Signal Selection and Analysis}
\label{sec:signal_selection}

Figure~\ref{fig:signals} shows signal profiles on WMT14 validation data. Drift and entropy converge sharply by step 12--14 ($t \approx 0.2$), coinciding precisely with $\hat{x}_0$ stabilization. In contrast, velocity $V_t$ remains high ($>$0.6) even after $\hat{x}_0$ has fully converged, because the trajectory $z_t$ continues moving along its flow even when the clean prediction is stable. This is expected: velocity measures trajectory dynamics while we care about prediction convergence. Decode stability $S_t$ correlates highly with entropy ($|\rho| > 0.95$), providing redundant information.

Based on this analysis, we select drift $D_t$ as the sole stopping signal for AdaELF. Drift captures embedding-level convergence (how much $\hat{x}_0$ is changing in the continuous embedding space) and requires only an $\mathcal{O}(BLD)$ vector norm, adding negligible overhead. Table~\ref{tab:ablation} shows that drift-only reaches 30.82 BLEU at 13.2 NFE, while the drift+entropy combination reaches 30.79 BLEU at 14.2 NFE: the two are tied in quality, and drift-only uses fewer steps. Entropy requires an additional decode-mode forward pass per monitored step, effectively doubling per-step cost, yet provides no benefit. We therefore adopt drift-only as the default and report results using this configuration.

\subsection{Adaptive Stopping Rule}

For each sample $i$ in a batch of size $B$, we independently determine a stopping point. Sample $i$ stops at the first step $n$ satisfying:
\begin{equation}
\text{stop}_i(n) = \mathbf{1}\left[(D_t^{(i)} < \tau_D) \wedge (n \geq M_\text{min})\right],
\label{eq:stopping}
\end{equation}
where $\tau_D$ is a calibrated drift threshold and $M_\text{min}$ is a minimum step floor that prevents premature stopping before the model has sufficient information. Upon stopping at step $n^*$, we store $\hat{x}_0^{(n^*)}$ for later decoding. Samples that never trigger the stopping condition use $\hat{x}_0^{(N)}$ at the final step.

The minimum step floor $M_\text{min}$ serves a critical role: at very early steps ($n < 4$), the model has seen little signal from the noise and its predictions are unreliable even if they happen to satisfy the threshold conditions by chance. We find empirically that $M_\text{min} \geq 8$ ensures robust stopping behavior across all tested tasks.

\subsubsection{Threshold Calibration.} We calibrate $(\tau_D, M_\text{min})$ efficiently via offline simulation on $K$ validation samples. The procedure is: (1) Run full $N$-step generation on $K$=128 samples, recording drift at every step. (2) For each configuration $(\tau_D, M_\text{min})$ on a grid (ODE: $\tau_D \in \{0.2, 0.4, 0.6, 0.8\}$; SDE: $\tau_D \in \{1.0, 1.5, 2.0, 3.0\}$; $M_\text{min} \in \{4, 8, 12, 16\}$), simulate adaptive stopping offline and compute average NFE and quality. (3) Select the Pareto-optimal configuration maximizing NFE reduction subject to quality retention $\geq$95\% of baseline. The total calibration cost is one full-step evaluation pass (approximately 5 minutes), and thresholds transfer well within task families.

\subsection{Batch-Adaptive Inference}

Sampling runs from $n=0$ to $N{-}2$, calling the model at the current time $t_n$; remaining active samples are decoded after the loop via a final model call. A key implementation consideration is batch handling: since different samples stop at different steps, we maintain a boolean mask of active samples. In practice, stopped samples still pass through the model to maintain GPU batch structure, but their stored $\hat{x}_0$ is not updated, resulting in negligible overhead. The early batch termination provides additional speedup when all samples converge before the maximum budget.

\begin{table*}[t]
\centering
\small
\begin{tabular}{l c ccc ccc ccc}
\toprule
& & \multicolumn{3}{c}{\textbf{OpenWebText}} & \multicolumn{3}{c}{\textbf{WMT14 De-En}} & \multicolumn{3}{c}{\textbf{XSum}} \\
\cmidrule(lr){3-5} \cmidrule(lr){6-8} \cmidrule(lr){9-11}
\textbf{Method} & \textbf{Train} & PPL$\downarrow$ & NFE$\downarrow$ & Speed$\uparrow$ & BLEU$\uparrow$ & NFE$\downarrow$ & Speed$\uparrow$ & R-2$\uparrow$ & NFE$\downarrow$ & Speed$\uparrow$ \\
\midrule
\multicolumn{11}{l}{\textit{Other DLMs (published results$^{\dagger}$, similar model scale 99--170M)}} \\
\quad MDLM \cite{sahoo2024simple} & \ding{51} & 28.5 & -- & -- & 18.4$^\dagger$ & -- & -- & 11.6$^\dagger$ & $\approx$64$^\dagger$ & -- \\
\quad Duo \cite{sahoo2025duo} & \ding{51} & 24.4 & -- & -- & 21.3$^\dagger$ & 1000$^\dagger$ & -- & 10.1$^\dagger$ & 1000$^\dagger$ & -- \\
\quad E2D2 \cite{arriola2025e2d2} & \ding{51} & 36.8 & -- & -- & 24.8$^\dagger$ & -- & -- & 8.3$^\dagger$ & $\approx$64$^\dagger$ & -- \\
\quad AR (99M) \cite{elf2024} & \ding{51} & -- & -- & -- & 25.2$^\dagger$ & -- & -- & 10.2$^\dagger$ & -- & -- \\
\midrule
\multicolumn{11}{l}{\textit{Standard ELF baselines (decode from trajectory endpoint $z_T$, train-free)}} \\
\quad Full-step (default) & \ding{55} & \underline{23.4} & 32 & 1.0$\times$ & \underline{30.45} & 64 & 1.0$\times$ & \underline{12.71} & 64 & 1.0$\times$ \\
\quad Half-step & \ding{55} & 36.0 & 16 & 2.0$\times$ & 30.15 & 32 & 2.0$\times$ & 12.51 & 32 & 2.0$\times$ \\
\quad Quarter-step & \ding{55} & 75.8 & 8 & 4.0$\times$ & 29.62 & 16 & 4.0$\times$ & 12.29 & 16 & 4.0$\times$ \\
\midrule
\multicolumn{11}{l}{\textit{Fixed $\hat{x}_0$-decode baselines (decode from clean prediction, no adaptive stopping, train-free)}} \\
\quad 16-step $\hat{x}_0$ & \ding{55} & 37.1 & 16 & 2.0$\times$ & 29.56 & 16 & 4.0$\times$ & 12.30 & 16 & 4.0$\times$ \\
\quad 8-step $\hat{x}_0$ & \ding{55} & 67.0 & 8 & 4.0$\times$ & 28.14 & 8 & 8.0$\times$ & 11.61 & 8 & 8.0$\times$ \\
\midrule
\multicolumn{11}{l}{\textit{Uniform early stopping ($\hat{x}_0$-decode at fixed NFE matching AdaELF mean, train-free)}} \\
\quad Uniform $\hat{x}_0$ & \ding{55} & 55.2 & 11 & 2.9$\times$ & 29.06 & 14 & 4.6$\times$ & 11.86 & 10 & 6.4$\times$ \\
\midrule
\rowcolor{gray!12}
\multicolumn{11}{l}{\textit{AdaELF (ours, train-free, $\hat{x}_0$-decode + adaptive)}} \\
\rowcolor{gray!12}
\quad \textbf{AdaELF} & \ding{55} & \textbf{21.0$_{\pm0.7}$} & \textbf{10.8} & \textbf{3.0$\times$} & \textbf{30.8$_{\pm0.1}$} & \textbf{13.2} & \textbf{4.8$\times$} & \textbf{12.9$_{\pm0.2}$} & \textbf{9.5} & \textbf{6.7$\times$} \\
\bottomrule
\end{tabular}
\caption{Comprehensive comparison across three generation tasks. \textbf{Train-free}: AdaELF and all ELF baselines require no retraining; compared DLMs use their own trained checkpoints. ``NFE'' is the average number of sampling steps per sample (for AdaELF, the stopping step); with CFG, each step calls the denoiser twice. ``Speed'' columns report the NFE ratio relative to the full-step default. $\dagger$Conditional-task numbers from \cite{elf2024}. Best quality in \textbf{bold}, second best \underline{underlined}.}
\label{tab:main}
\end{table*}

\section{Experiments}
\label{sec:experiments}

\subsection{Experimental Setup}

\subsubsection{Model.} We use ELF-Base (105M parameters) with a frozen T5-Small encoder \cite{raffel2020exploring} ($D$=512) and a learned 12-layer Transformer denoiser with shared-weight architecture \cite{elf2024}. The same network serves both denoising and decoding (via a mode token), with a factored unembedding projection ($D \to 128 \to |V|$) for token prediction. The model uses rotary position embeddings (RoPE). Maximum sequence lengths are task-specific: 128 for WMT14, 1024 for OpenWebText, and 1088 for XSum.

\subsubsection{Tasks and Metrics.} We evaluate on three generation tasks: (1) \textit{OpenWebText} (OWT) \cite{gokaslan2019openwebtext,gao2021pile}: unconditional generation using 32-step SDE sampling with noise coefficient $\gamma$=1.5, measured by perplexity (PPL$\downarrow$) via GPT-2 Large \cite{radford2019language}; (2) \textit{WMT14 De-En} \cite{bojar2014findings}: conditional translation using 64-step ODE with classifier-free guidance (CFG scale=2), measured by SacreBLEU$\uparrow$ \cite{post2018call}; (3) \textit{XSum} \cite{narayan2018dont}: conditional summarization using 64-step ODE with CFG=2, measured by ROUGE-2$\uparrow$. These cover both unconditional and conditional generation with both ODE and SDE samplers.

\subsubsection{Baselines.} We compare against three internal baselines and four external models. Internal baselines: (1) Fixed-step $z_T$-decode at 8, 16, 32, 64 steps (naive step reduction); (2) Fixed-step $\hat{x}_0$-decode at 8 and 16 steps (isolating the decode insight from adaptive stopping); (3) Uniform $\hat{x}_0$ early stopping, which stops all samples at a fixed step count matching AdaELF's mean NFE and decodes from $\hat{x}_0$ (isolating per-sample adaptivity from the decode insight). All fixed-step baselines, including Uniform $\hat{x}_0$, use ELF's standard $N$-step logit-normal schedule over $[0,1]$. External models: MDLM \cite{sahoo2024simple} (masked discrete diffusion), Duo \cite{sahoo2025duo} (discrete diffusion with uniform-noise dynamics), E2D2 \cite{arriola2025e2d2} (encoder-decoder discrete diffusion), and an autoregressive baseline AR (99M) from \cite{elf2024}. These provide context on ELF's relative quality against the broader DLM landscape.

\subsubsection{Implementation.} Thresholds are calibrated on 128 validation samples per task via the offline procedure described above. Final evaluation uses 500 separate test samples per task. Calibrated drift thresholds: WMT (ODE): $\tau_D\!=\!0.60$, $M_\text{min}\!=\!12$; XSum (ODE): $\tau_D\!=\!0.40$, $M_\text{min}\!=\!8$; OWT (SDE): $\tau_D\!=\!2.0$, $M_\text{min}\!=\!8$. All experiments use a single NVIDIA H200 GPU with batch size 32, float32 precision, and 10 warm-up iterations (discarded) before timing. Wall-clock measurements use CUDA synchronization barriers. Metrics exclude PAD, EOS, and conditioning tokens.

\subsection{Main Results}

Table~\ref{tab:main} presents results across three tasks. The top section contextualizes ELF against other diffusion language models at similar scale (99--170M), with conditional-task numbers ($\dagger$) from \cite{elf2024}. These DLMs are also iterative samplers and reach lower quality than ELF.

AdaELF achieves strong improvements across all three tasks. On WMT14 De-En, AdaELF attains $30.8 \pm 0.1$ BLEU with 13.2 average NFE (drift-only, mean over 3 seeds, 500 samples), a 79\% NFE reduction while exceeding the 64-step baseline quality (30.45 BLEU). On XSum, AdaELF achieves 12.9 ROUGE-2 at 9.5 NFE, an 85\% NFE reduction while matching the 64-step baseline (R-1$=$35.2, R-2$=$12.9, R-L$=$28.0 for AdaELF vs.\ R-1$=$35.8, R-2$=$12.7, R-L$=$27.7 for baseline). On OpenWebText (SDE sampling), AdaELF achieves $21.0 \pm 0.7$ PPL with 66\% NFE reduction, a 2.4-point PPL improvement over the 32-step $z_T$ baseline.

To verify that AdaELF's PPL improvement does not arise from diversity collapse, we measure distinct $n$-gram ratios and unigram entropy across all OWT configurations. The 32-step $z_T$ baseline produces D-1$=$0.089, D-2$=$0.485, UE$=$10.2. Fixed $\hat{x}_0$-decode at 32 steps yields similar diversity (D-1$=$0.090, D-2$=$0.485, UE$=$10.2), confirming that $\hat{x}_0$-decoding itself does not reduce diversity. AdaELF shows a notable diversity reduction (D-1$=$0.060, D-2$=$0.327, UE$=$8.1): D-1 drops 33\%, D-2 drops 33\%, and unigram entropy drops 21\%. This indicates that adaptive stopping selects for more confident, lower-entropy outputs. PPL improves 10\% (23.4$\to$21.0) while D-2 decreases 33\%, representing a genuine quality-diversity tradeoff analogous to reducing temperature in autoregressive decoding. Fixed $\hat{x}_0$-decode at 8 steps has higher diversity (D-1$=$0.102, D-2$=$0.547) but much worse PPL (67.0), confirming that the metrics are not trivially coupled.

Comparing the three baseline families isolates AdaELF's two contributions. Fixed $\hat{x}_0$-decode improves over $z_T$-decode at low NFE (OWT 8-step: 67.0 vs.\ 75.8 PPL) but lacks per-sample adaptivity. Uniform $\hat{x}_0$ stopping (at AdaELF's mean NFE) degrades substantially: WMT drops from 30.8 to 29.06 BLEU and OWT from 21.0 to 55.2 PPL. This confirms that per-sample adaptive stopping is essential: a uniform budget wastes computation on easy samples while under-serving hard ones.

\subsection{Ablation Study}

\begin{table}[t]
\centering
\small
\begin{tabular}{@{}l cc r@{}}
\toprule
\textbf{Configuration} & \textbf{Avg NFE}$\downarrow$ & \textbf{BLEU}$\uparrow$ & \textbf{Reduction}$\uparrow$ \\
\midrule
\multicolumn{4}{c}{\textit{Signal selection ($M_\text{min}$=12, $\hat{x}_0$-decode)}} \\
\cmidrule(lr){1-4}
\rowcolor{gray!12}
\multicolumn{1}{@{}>{\columncolor{gray!12}[0pt][\tabcolsep]}l}{Drift $D_t$ only (default)} & \textbf{13.2} & \textbf{30.82} & \multicolumn{1}{>{\columncolor{gray!12}[\tabcolsep][0pt]}r@{}}{\textbf{79.4\%}} \\
Entropy $H_t$ only & 14.0 & 30.72 & 78.1\% \\
$D_t$ + $H_t$ & 14.2 & 30.79 & 77.8\% \\
$D_t$ + $V_t$ + $H_t$ & 39.5 & 30.29 & 38.3\% \\
All four signals & 39.6 & 30.29 & 38.1\% \\
\midrule
\multicolumn{4}{c}{\textit{Minimum step floor (Drift $D_t$ only, $\hat{x}_0$-decode)}} \\
\cmidrule(lr){1-4}
$M_\text{min}$ = 4 & 7.9 & 30.51 & 87.7\% \\
$M_\text{min}$ = 8 & 10.5 & 30.75 & 83.6\% \\
\rowcolor{gray!12}
\multicolumn{1}{@{}>{\columncolor{gray!12}[0pt][\tabcolsep]}l}{$M_\text{min}$ = 12 (default)} & 13.2 & 30.82 & \multicolumn{1}{>{\columncolor{gray!12}[\tabcolsep][0pt]}r@{}}{79.4\%} \\
$M_\text{min}$ = 16 & 16.5 & 30.83 & 74.2\% \\
\bottomrule
\end{tabular}
\caption{Ablation on WMT14 (BLEU$\uparrow$). Top panel: which convergence signals to use. Drift-only achieves the best quality-efficiency tradeoff; adding velocity makes stopping too conservative (only 38\% reduction). Bottom panel: effect of minimum step floor $M_\text{min}$ (drift-only).}
\label{tab:ablation}
\end{table}

Table~\ref{tab:ablation} ablates design choices on WMT14. The signal selection study (top) shows that drift-only achieves the best quality-efficiency tradeoff (30.82 BLEU at 13.2 NFE): it ties with drift+entropy in BLEU (30.79) while using fewer steps (13.2 vs.\ 14.2 NFE). Adding velocity norm makes stopping overly conservative (only 38\% reduction), as velocity remains non-negligible even after $\hat{x}_0$ converges.

The minimum-step-floor study (bottom) shows that $\hat{x}_0$ converges early: even $M_\text{min}$=8 achieves 30.75 BLEU with 83.6\% reduction. AdaELF with $M_\text{min}$=12 surpasses the fixed 16-step $\hat{x}_0$-decode baseline (29.56 BLEU) despite using fewer average steps, confirming that per-sample adaptive allocation provides substantial value beyond any fixed budget. Sweeping CFG shows quality improves up to CFG=2 (30.82 BLEU, 13.2 NFE), while CFG$\geq$3 destabilizes convergence signals, delaying stopping. On XSum, WMT-calibrated thresholds achieve 13.1 ROUGE-2 at 13.1 NFE, versus 12.9 at 9.5 NFE under task-specific calibration.

\subsection{Quality-Efficiency Trade-off}

\begin{figure}[t]
\centering
\includegraphics{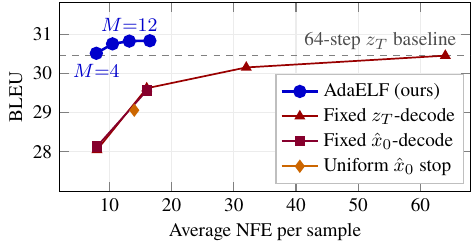}
\caption{Quality-efficiency Pareto frontier on WMT14 (drift-only). AdaELF (blue) consistently outperforms all other methods across NFE budgets. Fixed $\hat{x}_0$-decode (purple) improves slightly over fixed $z_T$ at low NFE. Uniform $\hat{x}_0$ stopping (orange, at AdaELF's mean NFE) degrades substantially, confirming that per-sample adaptive stopping is essential. The dashed line marks the 64-step baseline; AdaELF matches it at 10.5 NFE and exceeds it from 13.2 NFE.}
\label{fig:pareto}
\end{figure}

Figure~\ref{fig:pareto} visualizes the Pareto frontier for all methods. AdaELF consistently outperforms the fixed-step $z_T$-decode curve across operating points. AdaELF with $M_\text{min} \geq 8$ matches the 64-step baseline quality (30.45 BLEU) while using 3--8$\times$ fewer steps. The adaptive stopping provides per-sample optimal stopping points rather than applying a uniform budget. The smooth trade-off curve allows practitioners to select an operating point matching their latency budget by adjusting $M_\text{min}$ alone, without any retraining.

\subsection{Analysis and Discussion}

\textbf{Why Does $\hat{x}_0$-Decode Work?}
Two properties of ELF enable AdaELF. First, x-prediction (Eq.~\ref{eq:flow}) directly estimates clean embeddings at every timestep, and since the decode pathway (Eq.~\ref{eq:ce}) is trained only on clean $x_0$, these predictions lie in its optimal input domain, whereas the trajectory endpoint $z_T$ retains discretization artifacts and (for SDE) stochastic noise. Second, $\hat{x}_0$ converges much earlier than the trajectory: embedding drift decreases 5$\times$ between steps 2 and 16, while decoder entropy drops 66$\times$ over the same interval. For SDE sampling, $\hat{x}_0$-decode achieves PPL 67.0 vs.\ 75.8 for $z_T$-decode at 8 steps because $\hat{x}_0$ is insulated from noise injection; for ODE sampling, both decode sources are equivalent, confirming $\hat{x}_0$ as a no-regret decode target.

\textbf{Adaptive Behavior and Overhead.}
AdaELF allocates compute per sample with tightly distributed NFE (WMT14: mean 13.2, IQR 12--14, max 31; XSum: median 9; OWT: mean 10.8, std 2.7). Drift monitoring requires only $\mathcal{O}(BLD)$ per step. Measured wall-clock speedups are 3.9$\times$ on WMT (6.0s vs.\ 23.2s for 500 samples), 4.2$\times$ on XSum (31.1s vs.\ 131.1s), and 3.0$\times$ on OWT. The gap between NFE reduction and wall-clock speedup arises from fixed per-batch costs (data loading, tokenization, final decoding) that are amortized differently; it is largest on XSum (6.7$\times$ NFE reduction vs.\ 4.2$\times$ wall-clock) because sequences are longest (1088 tokens).

\textbf{Generalization.}
AdaELF requires (1) an $\hat{x}_0$ estimate at each step and (2) token decoding from the clean embedding estimate. As a preliminary case study, we apply drift-based stopping to Diffusion-LM \cite{li2022diffusionlm} on the E2E NLG dataset (2000 steps), observing similar convergence behavior and achieving 89\% NFE reduction with $\sim$9$\times$ speedup and equivalent quality. This suggests the phenomenon generalizes to continuous embedding-space models with x-prediction. Higher-order solvers (DPM-Solver \cite{lu2022dpmsolver}) and optimized fixed schedules represent complementary acceleration strategies; combining them with AdaELF is a promising direction.

\textbf{Quality-Diversity Tradeoff.}
The PPL improvement on OWT (23.4$\to$21.0) accompanies a diversity reduction (D-2 drops 33\%, from 0.485 to 0.327). This tradeoff is analogous to reducing temperature in autoregressive decoding: adaptive stopping preferentially terminates high-confidence samples, yielding more fluent but less varied outputs. Importantly, fixed $\hat{x}_0$-decode at the same NFE does not reduce diversity (D-2=0.485 at 32 steps), confirming that the diversity reduction is specific to per-sample adaptive selection rather than the decode pathway itself. The tradeoff can be controlled via the threshold $\tau_D$: lower thresholds stop later, preserving more diversity at the cost of higher NFE. Users can thus select operating points along the quality-diversity frontier by adjusting a single parameter without retraining.

\textbf{Limitations and Broader Applicability.}
AdaELF assumes access to the clean embedding estimate $\hat{x}_0^{(t)}$ at each denoising step, which is naturally available in x-prediction models (ELF, MDLM) but requires adaptation for $\epsilon$-prediction architectures where $\hat{x}_0$ must be derived via the noise schedule. The drift threshold $\tau_D$ is currently set globally; per-token or per-position thresholds could better accommodate heterogeneous convergence rates across sequence positions (e.g., function words converge faster than content words). The method is orthogonal to and composable with architectural speedups (distillation, caching) and solver improvements (DPM-Solver++, DEIS), suggesting that combining these approaches could yield multiplicative gains. Extension to multi-modal embedding flows (e.g., joint text-image generation) is promising but requires investigation of cross-modal convergence patterns, since visual and textual components may exhibit different drift dynamics.

\section{Conclusion}

We introduce AdaELF, a training-free method that exploits early $\hat{x}_0$ convergence in continuous embedding flows for adaptive sampling. By monitoring embedding drift with negligible overhead, AdaELF achieves 66--85\% NFE reduction and 3.0--4.2$\times$ wall-clock speedup across three tasks while maintaining or improving generation quality, controllable via a single threshold parameter. In unconditional generation, the same threshold sets the balance between perplexity and diversity, so that an operating point can be selected without retraining. A preliminary study on Diffusion-LM, in which drift-based stopping removes 89\% of the sampling steps at equivalent quality, indicates that the early convergence of $\hat{x}_0$ is not specific to ELF. Future work includes per-token thresholds, the combination of AdaELF with higher-order solvers and distillation, and the extension to multi-modal embedding flows such as joint text-image generation.

\section*{Acknowledgments}
YZ. Huang and K. Wang would like to acknowledge the support in part from UKRI Innovate UK COMET projects (10099265) and UKRI under the Horizon Europe funding guarantee (EP/Y028031/1, EP/Y03743X/1), as part of the European Commission MSCA staff exchange COVER and HarmonicAI projects (101086228 and 101131117), as well as the NVIDIA Academic Grant Program. K. Wang would like to acknowledge the support in part by the Royal Society Industry Fellow scheme (IF\textbackslash R2\textbackslash 23200104). YZ. Huang would like to appreciate the Brunel internal Research Conference Support Scheme (12334207). We also thank the anonymous reviewers for their constructive feedback.

\bibliography{references}

\end{document}